\pdfoutput=1
\documentclass[10pt,twocolumn,letterpaper]{article}

\usepackage{duocache-preprint}

\usepackage{cuted} 

\usepackage{currfile} 

\usepackage{caption} 

\usepackage{microtype}

\renewcommand{\paragraph}[1]{\vspace{.15em}\noindent\textbf{#1}\ } 

\usepackage{amsmath,amssymb}
\usepackage{float}
\usepackage{xspace}
\newcommand{\method}{DuoCache\xspace}
\newcommand{\duogate}{DuoGate\xspace}
\newcommand{\duofix}{DuoFix\xspace}
\newcommand{\tol}{\tau}                   
\newcommand{\vel}{v}                       
\usepackage{algorithm}
\usepackage{algpseudocode}
\usepackage{amsthm}

\newcommand{\igrid}{\mathcal{G}}            
\newcommand{\egrid}{\mathcal{E}}            
\newcommand{\rate}{r}                      
\AtBeginDocument{%
  \setlength{\abovedisplayskip}{5pt plus 2pt minus 2pt}%
  \setlength{\belowdisplayskip}{5pt plus 2pt minus 2pt}%
}

\usepackage{tikz}
\usetikzlibrary{arrows.meta}

\definecolor{linkblue}{rgb}{0.21,0.49,0.74}
\usepackage[pagebackref,breaklinks,colorlinks,allcolors=linkblue]{hyperref}

\title{DuoCache: Sparse Evaluation Grid Caching for Accelerating Diffusion Models}

\author{%
Zongze Li\footnotemark[1]\\
Beijing University of Posts and Telecommunications
\and
Xiang Tang\footnotemark[1]\\
Beijing University of Posts and Telecommunications
\and
Feiyu Shi\\
China University of Geosciences (Beijing)
\and
Hao Wu
\and
Ke Li\\
Beijing University of Posts and Telecommunications
\and
Keliang Chen\footnotemark[2]\\
Beijing University of Posts and Telecommunications
}

\begin{document}
\setlength{\abovecaptionskip}{6pt}
\setlength{\textfloatsep}{12pt plus 2pt minus 2pt}
\setlength{\dbltextfloatsep}{12pt plus 2pt minus 2pt}
\setlength{\floatsep}{8pt plus 2pt minus 2pt}
\setlength{\dblfloatsep}{8pt plus 2pt minus 2pt}
\setlength{\intextsep}{12pt plus 2pt minus 2pt}
\setlength{\stripsep}{12pt plus 2pt minus 2pt}
\raggedbottom
\maketitle
\begingroup
\renewcommand{\thefootnote}{\fnsymbol{footnote}}%
\footnotetext[1]{Zongze Li and Xiang Tang contributed equally to this work.}%
\footnotetext[2]{Keliang Chen is the corresponding author.}%
\endgroup
\begin{strip}
\centering
\resizebox{\linewidth}{!}{
\begingroup%
\definecolor{CInk}{HTML}{1E293B}%
\definecolor{CSub}{HTML}{475569}%
\definecolor{CMuted}{HTML}{94A3B8}%
\definecolor{CBorder}{HTML}{CBD5E1}%
\definecolor{CGrid}{HTML}{E2E8F0}%
\definecolor{CCanvas}{HTML}{F8FAFC}%
\definecolor{CRef}{HTML}{0284C7}%
\definecolor{CRose}{HTML}{E11D48}%
\definecolor{CRoseDark}{HTML}{BE123C}%
\definecolor{CRoseSoft}{HTML}{FFE4E6}%
\definecolor{CRoseFoot}{HTML}{FFF5F7}%
\definecolor{CIndigo}{HTML}{4F46E5}%
\definecolor{CIndigoDark}{HTML}{3730A3}%
\definecolor{CIndigoBg}{HTML}{EEF2FF}%
\definecolor{CIndigoFoot}{HTML}{F5F7FF}%
\definecolor{CIndigoBorder}{HTML}{C7D2FE}%
\definecolor{CTeal}{HTML}{0D9488}%
\definecolor{CTealDark}{HTML}{0F766E}%
\definecolor{CAmber}{HTML}{D97706}%
\definecolor{CAmberDark}{HTML}{B45309}%

\tikzset{%
  tt/.style={inner sep=0bp,outer sep=0bp,text=CInk,font=\fontsize{6.8bp}{8.2bp}\selectfont},%
  tfoot/.style={inner sep=0bp,outer sep=0bp,text=CInk,font=\fontsize{6.65bp}{8.0bp}\selectfont},%
  ts/.style={tt,font=\fontsize{6.2bp}{7.3bp}\selectfont},%
  tmini/.style={tt,font=\fontsize{5.7bp}{6.7bp}\selectfont},%
  ttl/.style={tt,anchor=west,font=\bfseries\fontsize{7.8bp}{9.2bp}\selectfont},%
  arr/.style={-{Stealth[length=3.8bp,width=3.0bp]}},%
  fixarr/.style={-{Stealth[length=3.2bp,width=2.8bp]}},%
  thumb/.style={inner sep=0bp,outer sep=0bp,anchor=south west},%
}%
\begin{tikzpicture}[x=1bp,y=1bp]
  \path[use as bounding box] (0,0) rectangle (504,164);

  \begin{scope}\clip[rounded corners=5.5bp] (1.00,1) rectangle (249.00,163.00);
    \fill[white] (1.00,1) rectangle (249.00,163.00);
    \fill[CCanvas] (1.00,144.80) rectangle (249.00,163.00);
    \fill[CRoseFoot] (1.00,1) rectangle (249.00,37.00);
    \draw[CGrid,line width=0.55bp] (1.00,144.80) -- (249.00,144.80);
    \draw[CRose!28,line width=0.6bp] (1.00,37.00) -- (249.00,37.00);
  \end{scope}
  \draw[rounded corners=5.5bp,draw=CBorder,line width=0.75bp] (1.00,1) rectangle (249.00,163.00);
  \node[ttl,text=CInk] at (10.00,153.90) {(a) Direct reuse on the full sampling grid $\igrid$};
  \fill[CInk!10,rounded corners=1.8bp] (9.90,116.30) rectangle (45.40,137.00);
  \node[thumb] at (9.00,117.20) {\includegraphics[width=35.5bp,height=19.8bp]{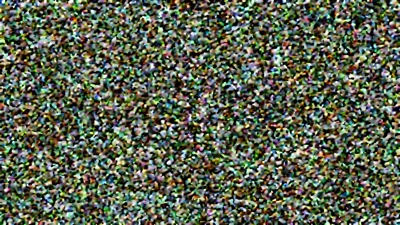}};
  \draw[CBorder,line width=0.55bp,rounded corners=1bp] (9.00,117.20) rectangle (44.50,137.00);
  \node[tmini,anchor=north,text=CSub] at (26.75,115.00) {noise ($t{=}1$)};
  \fill[CInk!10,rounded corners=1.8bp] (205.40,78.60) rectangle (241.40,99.50);
  \node[thumb] at (204.50,79.50) {\includegraphics[width=36bp,height=20bp]{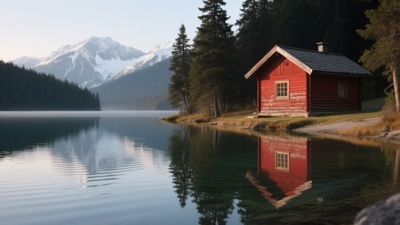}};
  \draw[CRef!75,line width=0.65bp,rounded corners=1bp] (204.50,79.50) rectangle (240.50,99.50);
  \node[tmini,anchor=north,text=CSub] at (222.50,77.30) {reference ($t{=}0$)};
  \fill[CInk] (185.00,131.95) rectangle (188.10,135.05);
  \node[tmini,anchor=west,text=CSub] at (189.80,133.50) {eval.};
  \filldraw[fill=CRoseSoft,draw=CRose,line width=0.55bp] (209.50,132.00) rectangle (212.50,135.00);
  \node[tmini,anchor=west,text=CRoseDark] at (214.20,133.50) {reused};
  \fill[CRoseSoft,fill opacity=0.60] (80.40,116.63) -- (83.56,114.89) -- (86.71,113.22) -- (89.87,111.61) -- (93.02,110.08) -- (96.18,108.60) -- (99.33,107.19) -- (102.49,105.85) -- (105.64,104.57) -- (108.80,103.35) -- (111.96,102.20) -- (115.11,101.10) -- (118.27,100.06) -- (121.42,99.09) -- (124.58,98.17) -- (127.73,97.31) -- (130.89,96.50) -- (134.04,95.75) -- (137.20,95.05) -- (140.36,94.40) -- (143.51,93.80) -- (146.67,93.26) -- (149.82,92.76) -- (152.98,92.31) -- (156.13,91.91) -- (159.29,91.55) -- (162.44,91.23) -- (165.60,90.96) -- (168.76,90.72) -- (171.91,90.52) -- (175.07,90.36) -- (178.22,90.23) -- (181.38,90.14) -- (184.53,90.07) -- (187.69,90.03) -- (190.84,90.00) -- (194.00,90.00) -- (194.00,76.05) -- (179.80,76.23) -- (165.60,79.81) -- (151.40,83.38) -- (137.20,86.96) -- (123.00,90.53) -- (108.80,99.23) -- (94.60,107.93) -- (80.40,116.63) -- cycle;
  \draw[CMuted!65,line width=0.5bp,dash pattern=on 1.6bp off 1.6bp] (52.00,52.70) -- (52.00,135.50);
  \draw[CMuted!65,line width=0.5bp,dash pattern=on 1.6bp off 1.6bp] (66.20,52.70) -- (66.20,125.33);
  \draw[CMuted!65,line width=0.5bp,dash pattern=on 1.6bp off 1.6bp] (80.40,52.70) -- (80.40,116.63);
  \draw[CMuted!65,line width=0.5bp,dash pattern=on 1.6bp off 1.6bp] (94.60,52.70) -- (94.60,107.93);
  \draw[CMuted!65,line width=0.5bp,dash pattern=on 1.6bp off 1.6bp] (108.80,52.70) -- (108.80,99.23);
  \draw[CMuted!65,line width=0.5bp,dash pattern=on 1.6bp off 1.6bp] (123.00,52.70) -- (123.00,90.53);
  \draw[CMuted!65,line width=0.5bp,dash pattern=on 1.6bp off 1.6bp] (137.20,52.70) -- (137.20,86.96);
  \draw[CMuted!65,line width=0.5bp,dash pattern=on 1.6bp off 1.6bp] (151.40,52.70) -- (151.40,83.38);
  \draw[CMuted!65,line width=0.5bp,dash pattern=on 1.6bp off 1.6bp] (165.60,52.70) -- (165.60,79.81);
  \draw[CMuted!65,line width=0.5bp,dash pattern=on 1.6bp off 1.6bp] (179.80,52.70) -- (179.80,76.23);
  \draw[CMuted!65,line width=0.5bp,dash pattern=on 1.6bp off 1.6bp] (194.00,52.70) -- (194.00,76.05);
  \draw[CRef,line width=1.15bp,dash pattern=on 3.2bp off 1.8bp] (52.00,135.50) -- (54.96,133.26) -- (57.92,131.08) -- (60.88,128.97) -- (63.83,126.92) -- (66.79,124.94) -- (69.75,123.02) -- (72.71,121.17) -- (75.67,119.37) -- (78.62,117.64) -- (81.58,115.97) -- (84.54,114.36) -- (87.50,112.81) -- (90.46,111.32) -- (93.42,109.89) -- (96.38,108.51) -- (99.33,107.19) -- (102.29,105.93) -- (105.25,104.73) -- (108.21,103.58) -- (111.17,102.48) -- (114.12,101.44) -- (117.08,100.45) -- (120.04,99.51) -- (123.00,98.62) -- (125.96,97.78) -- (128.92,97.00) -- (131.88,96.26) -- (134.83,95.57) -- (137.79,94.92) -- (140.75,94.32) -- (143.71,93.77) -- (146.67,93.26) -- (149.62,92.79) -- (152.58,92.36) -- (155.54,91.98) -- (158.50,91.63) -- (161.46,91.33) -- (164.42,91.05) -- (167.38,90.82) -- (170.33,90.62) -- (173.29,90.45) -- (176.25,90.31) -- (179.21,90.20) -- (182.17,90.12) -- (185.12,90.06) -- (188.08,90.02) -- (191.04,90.00) -- (194.00,90.00);
  \node[ts,anchor=south west,text=CRef] at (103.12,108.99) {full-step ODE};
  \draw[CInk,line width=1.35bp] (52.00,135.50) -- (66.20,125.33) -- (80.40,116.63);
  \draw[CRose,line width=1.35bp] (80.40,116.63) -- (94.60,107.93) -- (108.80,99.23) -- (123.00,90.53);
  \draw[CInk,line width=1.35bp] (123.00,90.53) -- (137.20,86.96);
  \draw[CRose,line width=1.35bp] (137.20,86.96) -- (151.40,83.38) -- (165.60,79.81) -- (179.80,76.23);
  \draw[CInk,line width=1.35bp] (179.80,76.23) -- (194.00,76.05);
  \filldraw[fill=CRoseSoft,draw=CRose,line width=0.55bp] (80.40,116.63) circle (1.45bp);
  \filldraw[fill=CRoseSoft,draw=CRose,line width=0.55bp] (94.60,107.93) circle (1.45bp);
  \filldraw[fill=CRoseSoft,draw=CRose,line width=0.55bp] (108.80,99.23) circle (1.45bp);
  \filldraw[fill=CRoseSoft,draw=CRose,line width=0.55bp] (137.20,86.96) circle (1.45bp);
  \filldraw[fill=CRoseSoft,draw=CRose,line width=0.55bp] (151.40,83.38) circle (1.45bp);
  \filldraw[fill=CRoseSoft,draw=CRose,line width=0.55bp] (165.60,79.81) circle (1.45bp);
  \fill[CInk] (52.00,135.50) circle (1.85bp);
  \fill[CInk] (66.20,125.33) circle (1.85bp);
  \fill[CInk] (123.00,90.53) circle (1.85bp);
  \fill[CInk] (179.80,76.23) circle (1.85bp);
  \filldraw[fill=white,draw=CRoseDark,line width=0.95bp] (194.00,76.05) circle (2.0bp);
  \draw[CRose,line width=0.7bp] (195.70,76.05) -- (197.20,76.05) -- (197.20,90.00) -- (195.70,90.00);
  \node[tmini,anchor=east,text=CRoseDark,font=\itshape\bfseries\fontsize{5.8bp}{6.6bp}\selectfont] at (190.45,83.53) {drift};
  \node[tmini,anchor=west,align=left,text=CSub] at (10.00,61.50) {Step-by-step\\integration on $\igrid$};
  \node[tmini,anchor=west,text=CSub] at (10.00,48.70) {history $\mathcal{H}$};
  \draw[CGrid,line width=0.7bp] (49.50,49.50) -- (196.50,49.50);
  \filldraw[fill=white,draw=CInk,line width=0.7bp] (191.95,47.45) rectangle (196.05,51.55);
  \draw[-{Stealth[length=2.3bp,width=2.0bp]},CInk!85,line width=0.72bp] (53.05,52.70) to[out=44,in=136] (65.15,52.70);
  \fill[CInk] (49.95,47.45) rectangle (54.05,51.55);
  \draw[-{Stealth[length=2.3bp,width=2.0bp]},CInk!85,line width=0.72bp] (67.25,52.70) to[out=44,in=136] (79.35,52.70);
  \fill[CInk] (64.15,47.45) rectangle (68.25,51.55);
  \draw[-{Stealth[length=2.3bp,width=2.0bp]},CRose,line width=0.72bp] (81.45,52.70) to[out=44,in=136] (93.55,52.70);
  \filldraw[fill=CRoseSoft,draw=CRose,line width=0.55bp] (78.55,47.65) rectangle (82.25,51.35);
  \draw[-{Stealth[length=2.3bp,width=2.0bp]},CRose,line width=0.72bp] (95.65,52.70) to[out=44,in=136] (107.75,52.70);
  \filldraw[fill=CRoseSoft,draw=CRose,line width=0.55bp] (92.75,47.65) rectangle (96.45,51.35);
  \draw[-{Stealth[length=2.3bp,width=2.0bp]},CRose,line width=0.72bp] (109.85,52.70) to[out=44,in=136] (121.95,52.70);
  \filldraw[fill=CRoseSoft,draw=CRose,line width=0.55bp] (106.95,47.65) rectangle (110.65,51.35);
  \draw[-{Stealth[length=2.3bp,width=2.0bp]},CInk!85,line width=0.72bp] (124.05,52.70) to[out=44,in=136] (136.15,52.70);
  \fill[CInk] (120.95,47.45) rectangle (125.05,51.55);
  \draw[-{Stealth[length=2.3bp,width=2.0bp]},CRose,line width=0.72bp] (138.25,52.70) to[out=44,in=136] (150.35,52.70);
  \filldraw[fill=CRoseSoft,draw=CRose,line width=0.55bp] (135.35,47.65) rectangle (139.05,51.35);
  \draw[-{Stealth[length=2.3bp,width=2.0bp]},CRose,line width=0.72bp] (152.45,52.70) to[out=44,in=136] (164.55,52.70);
  \filldraw[fill=CRoseSoft,draw=CRose,line width=0.55bp] (149.55,47.65) rectangle (153.25,51.35);
  \draw[-{Stealth[length=2.3bp,width=2.0bp]},CRose,line width=0.72bp] (166.65,52.70) to[out=44,in=136] (178.75,52.70);
  \filldraw[fill=CRoseSoft,draw=CRose,line width=0.55bp] (163.75,47.65) rectangle (167.45,51.35);
  \draw[-{Stealth[length=2.3bp,width=2.0bp]},CInk!85,line width=0.72bp] (180.85,52.70) to[out=44,in=136] (192.95,52.70);
  \fill[CInk] (177.75,47.45) rectangle (181.85,51.55);
  \draw[CRose,line width=0.95bp,line cap=round] (10.60,23.90) -- (14.40,27.70);
  \draw[CRose,line width=0.95bp,line cap=round] (10.60,27.70) -- (14.40,23.90);
  \node[tfoot,anchor=west] at (18.50,25.80) {{\color{CRoseDark}\textbf{Per-FLOPs tuning:}} re-tune threshold for each FLOPs budget};
  \draw[CRose,line width=0.95bp,line cap=round] (10.60,9.70) -- (14.40,13.50);
  \draw[CRose,line width=0.95bp,line cap=round] (10.60,13.50) -- (14.40,9.70);
  \node[tfoot,anchor=west] at (18.50,11.60) {{\color{CRoseDark}\textbf{Unfixed reuse:}} stretched steps \& reused outputs in history $\mathcal{H}$};
  \begin{scope}\clip[rounded corners=5.5bp] (255.00,1) rectangle (503.00,163.00);
    \fill[white] (255.00,1) rectangle (503.00,163.00);
    \fill[CIndigoBg] (255.00,144.80) rectangle (503.00,163.00);
    \fill[CIndigoFoot] (255.00,1) rectangle (503.00,37.00);
    \draw[CIndigoBorder,line width=0.55bp] (255.00,144.80) -- (503.00,144.80);
    \draw[CIndigoBorder,line width=0.6bp] (255.00,37.00) -- (503.00,37.00);
  \end{scope}
  \draw[rounded corners=5.5bp,draw=CIndigo!75,line width=0.85bp] (255.00,1) rectangle (503.00,163.00);
  \node[ttl,text=CIndigoDark] at (264.00,153.90) {(b) \method{} on the sparse evaluation grid $\egrid\subseteq\igrid$};
  \draw[CGrid,line width=0.5bp,dash pattern=on 1.6bp off 1.6bp] (306.00,52.70) -- (306.00,135.50);
  \draw[CGrid,line width=0.5bp,dash pattern=on 1.6bp off 1.6bp] (320.20,52.70) -- (320.20,125.33);
  \draw[CGrid,line width=0.5bp,dash pattern=on 1.6bp off 1.6bp] (377.00,52.70) -- (377.00,98.62);
  \draw[CGrid,line width=0.5bp,dash pattern=on 1.6bp off 1.6bp] (433.80,52.70) -- (433.80,90.18);
  \draw[CGrid,line width=0.5bp,dash pattern=on 1.6bp off 1.6bp] (448.00,52.70) -- (448.00,90.00);
  \fill[CInk!10,rounded corners=1.8bp] (263.90,116.30) rectangle (299.40,137.00);
  \node[thumb] at (263.00,117.20) {\includegraphics[width=35.5bp,height=19.8bp]{fig/teaser_assets/noise.jpg}};
  \draw[CBorder,line width=0.55bp,rounded corners=1bp] (263.00,117.20) rectangle (298.50,137.00);
  \node[tmini,anchor=north,text=CSub] at (280.75,115.00) {noise ($t{=}1$)};
  \fill[CInk!10,rounded corners=1.8bp] (459.40,78.60) rectangle (495.40,99.50);
  \node[thumb] at (458.50,79.50) {\includegraphics[width=36bp,height=20bp]{fig/teaser_assets/full.jpg}};
  \draw[CRef!75,line width=0.65bp,rounded corners=1bp] (458.50,79.50) rectangle (494.50,99.50);
  \node[tmini,anchor=north,text=CSub] at (476.50,77.30) {reference ($t{=}0$)};
  \fill[CIndigo] (432.50,131.95) rectangle (435.60,135.05);
  \node[tmini,anchor=west,text=CSub] at (437.30,133.50) {eval.\ ($\egrid$)};
  \fill[CMuted!65] (467.00,133.50) circle (0.95bp);
  \node[tmini,anchor=west,text=CMuted!90!black] at (469.70,133.50) {skipped};
  \draw[CRef,line width=1.15bp,dash pattern=on 3.2bp off 1.8bp] (306.00,135.50) -- (308.96,133.26) -- (311.92,131.08) -- (314.88,128.97) -- (317.83,126.92) -- (320.79,124.94) -- (323.75,123.02) -- (326.71,121.17) -- (329.67,119.37) -- (332.62,117.64) -- (335.58,115.97) -- (338.54,114.36) -- (341.50,112.81) -- (344.46,111.32) -- (347.42,109.89) -- (350.38,108.51) -- (353.33,107.19) -- (356.29,105.93) -- (359.25,104.73) -- (362.21,103.58) -- (365.17,102.48) -- (368.12,101.44) -- (371.08,100.45) -- (374.04,99.51) -- (377.00,98.62) -- (379.96,97.78) -- (382.92,97.00) -- (385.88,96.26) -- (388.83,95.57) -- (391.79,94.92) -- (394.75,94.32) -- (397.71,93.77) -- (400.67,93.26) -- (403.62,92.79) -- (406.58,92.36) -- (409.54,91.98) -- (412.50,91.63) -- (415.46,91.33) -- (418.42,91.05) -- (421.38,90.82) -- (424.33,90.62) -- (427.29,90.45) -- (430.25,90.31) -- (433.21,90.20) -- (436.17,90.12) -- (439.12,90.06) -- (442.08,90.02) -- (445.04,90.00) -- (448.00,90.00);
  \node[ts,anchor=south west,text=CRef] at (357.12,108.99) {full-step ODE};
  \draw[CIndigo,line width=1.4bp] (306.00,135.50) -- (320.20,125.33);
  \draw[arr,CIndigo!85,line width=1.45bp] (320.20,125.33) -- (375.50,86.18);
  \draw[fixarr,CTeal,line width=1.6bp] (377.00,86.92) -- (377.00,96.62);
  \draw[arr,CIndigo!85,line width=1.45bp] (377.00,98.32) -- (432.30,79.98);
  \draw[fixarr,CTeal,line width=1.6bp] (433.80,81.28) -- (433.80,87.98);
  \draw[arr,CIndigo!85,line width=1.4bp] (433.80,89.68) -- (446.40,89.43);
  \filldraw[fill=white,draw=CIndigo!85,line width=0.85bp] (377.00,85.12) circle (1.85bp);
  \filldraw[fill=CInk,draw=CTeal,line width=0.8bp] (377.00,98.32) circle (1.9bp);
  \node[tmini,fill=white,inner sep=1.2bp,anchor=north,text=CTealDark,font=\bfseries\fontsize{5.8bp}{6.6bp}\selectfont] at (377.00,82.82) {\duofix: interval fix};
  \filldraw[fill=white,draw=CIndigo!85,line width=0.85bp] (433.80,79.48) circle (1.85bp);
  \filldraw[fill=CInk,draw=CTeal,line width=0.8bp] (433.80,89.68) circle (1.9bp);
  \filldraw[fill=CIndigo,draw=white,line width=0.6bp] (448.00,89.40) circle (2.05bp);
  \fill[CInk] (306.00,135.50) circle (1.85bp);
  \fill[CInk] (320.20,125.33) circle (1.85bp);
  \node[tmini,anchor=west,align=left,text=CIndigo,font=\bfseries\fontsize{5.7bp}{6.7bp}\selectfont] at (264.00,61.50) {Interval\\integration on $\boldsymbol{\egrid}$};
  \node[tmini,anchor=west,text=CIndigo,font=\bfseries\fontsize{5.7bp}{6.7bp}\selectfont] at (264.00,48.70) {history $\boldsymbol{\mathcal{H}^{\egrid}}$};
  \draw[CGrid,line width=0.7bp] (303.50,49.50) -- (450.50,49.50);
  \filldraw[fill=white,draw=CIndigo,line width=0.7bp] (445.95,47.45) rectangle (450.05,51.55);
  \fill[CIndigo] (303.95,47.45) rectangle (308.05,51.55);
  \fill[CIndigo] (318.15,47.45) rectangle (322.25,51.55);
  \fill[CMuted!55] (334.40,49.50) circle (0.8bp);
  \fill[CMuted!55] (348.60,49.50) circle (0.8bp);
  \fill[CMuted!55] (362.80,49.50) circle (0.8bp);
  \fill[CIndigo] (374.95,47.45) rectangle (379.05,51.55);
  \fill[CMuted!55] (391.20,49.50) circle (0.8bp);
  \fill[CMuted!55] (405.40,49.50) circle (0.8bp);
  \fill[CMuted!55] (419.60,49.50) circle (0.8bp);
  \fill[CIndigo] (431.75,47.45) rectangle (435.85,51.55);
  \draw[-{Stealth[length=2.3bp,width=2.0bp]},CIndigo,line width=0.95bp] (307.05,52.70) to[out=44,in=136] (319.15,52.70);
  \draw[-{Stealth[length=2.3bp,width=2.0bp]},CIndigo,line width=0.95bp] (321.25,52.70) to[out=24,in=156] (375.95,52.70);
  \draw[-{Stealth[length=2.3bp,width=2.0bp]},CIndigo,line width=0.95bp] (378.05,52.70) to[out=24,in=156] (432.75,52.70);
  \draw[-{Stealth[length=2.3bp,width=2.0bp]},CIndigo,line width=0.95bp] (434.85,52.70) to[out=44,in=136] (446.95,52.70);
  \draw[-{Stealth[length=2.6bp,width=2.5bp]},CAmberDark,line width=1.15bp] (377.00,40.00) -- (377.00,46.80);
  \draw[-{Stealth[length=2.6bp,width=2.5bp]},CAmberDark,line width=1.15bp] (433.80,40.00) -- (433.80,46.80);
  \node[tmini,anchor=east,text=CAmberDark,font=\bfseries\fontsize{5.7bp}{6.7bp}\selectfont] at (372.80,41.50) {\duogate};
  \draw[CAmberDark,line width=1.05bp,line cap=round,line join=round] (264.30,25.70) -- (265.90,24.00) -- (268.90,27.70);
  \node[tfoot,anchor=west] at (272.50,25.80) {{\color{CAmberDark}\textbf{\duogate:}} one inference run links $\tol$ to FLOPs; select nodes online};
  \draw[CTeal,line width=1.05bp,line cap=round,line join=round] (264.30,11.50) -- (265.90,9.80) -- (268.90,13.50);
  \node[tfoot,anchor=west] at (272.50,11.60) {{\color{CTealDark}\textbf{\duofix:}} interval update \& real-evaluation history $\mathcal{H}^{\egrid}$};
\end{tikzpicture}%
\endgroup%
}
\captionsetup{hypcap=false}

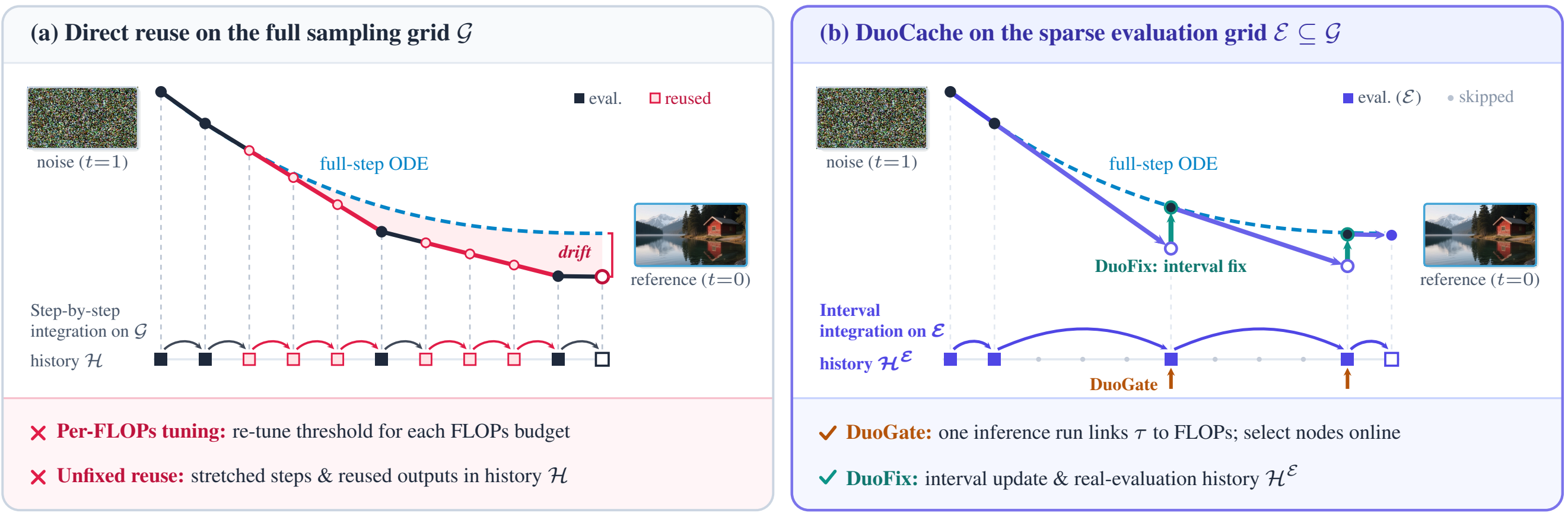
\captionof{figure}{\textbf{Budget-calibrated caching on the sparse evaluation grid ($\egrid\subseteq\igrid$).}
(a) Threshold-based online caching on the full sampling grid $\igrid$ requires threshold tuning for each FLOPs budget. Skipped nodes still advance the state with reused predictions, which also enter multistep history $\mathcal H$, propagating reuse error.
(b) \duogate selects evaluation nodes online from velocity drift (orange arrows) and computes tolerance $\tol$ for a target FLOPs budget from one inference run. \duofix replaces these step-by-step updates with interval integration on $\egrid$ and constructs multistep history $\mathcal H^{\egrid}$ only from actual evaluations, reducing reuse error without extra network calls.}
\captionsetup{hypcap=true}
\label{fig:\currfilebase}%
\end{strip}

\begin{abstract}
Diffusion models achieve high-quality image and video generation, but their sequential denoising process requires repeated neural network evaluations, resulting in high inference latency.
Training-free caching methods exploit redundancy between sampling steps by skipping part of the network computation and reusing previously computed outputs or intermediate features.
From the sampling ODE perspective, actual network evaluations form a sparse evaluation grid whose node selection and interval integration jointly determine compute and output fidelity.
We introduce \method, a training-free framework for jointly constructing the evaluation grid and integrating on it.
It selects evaluation nodes online from velocity drift and uses one inference run to estimate tolerances for target compute budgets.
On the resulting grid, it aligns interval updates and multistep history with actual evaluations, using refreshed predictions to improve fidelity across solvers without additional network evaluations.
Extensive experiments across visual generation models and caching baselines demonstrate state-of-the-art speed--output-fidelity trade-offs.
\end{abstract}

\section{Introduction}
\label{sec:intro}

In recent years, diffusion models based on the Flow Matching (FM) paradigm~\cite{flowmatching} have achieved remarkable success in visual generation, exemplified by Qwen-Image~\cite{qwenimage}, FLUX.2~\cite{flux2}, and Wan2.1~\cite{wan}.
Sampling requires a sequence of network evaluations along the generative trajectory, making inference latency a bottleneck for practical applications.
Existing methods reduce sampling costs through distillation~\cite{dmd}, quantization~\cite{svdquant}, or efficient attention~\cite{sageattention}.
However, these approaches can introduce additional training costs or require task-specific adaptation.

Training-free caches exploit redundancy between sampling steps, skipping network evaluations and reusing earlier outputs to approximate the full sampler's output for the same prompt and seed at lower cost.
Existing approaches mainly accelerate sampling through threshold-based online gating~\cite{teacache,seacache,easycache}, offline schedule optimization and error compensation~\cite{lemica,ertacache}, or local-model-based feature prediction~\cite{taylorseer}.

Diffusion and flow-based generation can be formulated through SDEs or ODEs~\cite{ddpm,scoresde,flowmatching}.
In ODE-based denoising, a numerical solver evaluates the neural network on the grid formed by the sampling timesteps, which we call the \emph{full sampling grid}, and uses its predictions to solve the ODE.
Caching skips neural network evaluations at some sampling timesteps, so the remaining timesteps with actual network evaluations form a sparse subset of the full sampling grid, which we call the \emph{evaluation grid}.
We therefore view diffusion caching as solving the ODE on a sparse evaluation grid while approximating the full-grid sampler's output.

Building on this observation, we propose \method with two components. \duogate selects network-evaluation nodes online from the full sampling grid to construct a sparse evaluation grid. \duofix organizes the solver's interval integration on this grid to reduce the deviation between cached sampling outputs and those obtained on the full sampling grid. \Cref{fig:teaser} illustrates how the two components work together.

\duogate constructs the evaluation grid online using a tolerance on velocity drift along the sampling trajectories of Flow Matching models.
The form of this gate also yields an approximate relation between tolerance and compute: after subtracting the fully evaluated prefix, the mean evaluation count is approximately inversely proportional to the tolerance.
With one inference run at a given tolerance, we estimate this relation and use it to select tolerances for target mean compute budgets without an additional threshold sweep.
\duofix handles integration on the evaluation grid by aligning solver update intervals with actual evaluation nodes and, for multistep solvers, constructing history from actual evaluations.
We further extend this design to the single-step Euler solver by deriving a closed-form endpoint correction.
This reduces cache-induced sampling error without additional network evaluations.

\method applies directly to pretrained Flow Matching models and supports Euler and multistep solvers such as UniPC~\cite{unipc} and DPM++~\cite{dpmsolverpp}, without architecture changes or retraining.
Experiments show that \method preserves the perceptual fidelity of full-sampling outputs with fewer network evaluations, achieving better speed--output-fidelity trade-offs than existing caches across image and video generation.
Our main contributions are threefold.
\begin{itemize}
    \item We revisit diffusion caching from the sampling ODE perspective and formulate it as node selection and interval integration on a sparse evaluation grid.
    \item We introduce \method, which uses \duogate to construct the evaluation grid online from velocity drift and estimate the tolerance--compute relation from one inference run, and \duofix to reduce sampling error through interval integration on this grid without additional network evaluations.
    \item Extensive experiments across image and video generation models demonstrate better speed--output-fidelity trade-offs than existing caching baselines.
\end{itemize}

\section{Related Work}
\label{sec:related}

\begin{figure*}[t]
    \centering
    \includegraphics[width=\linewidth]{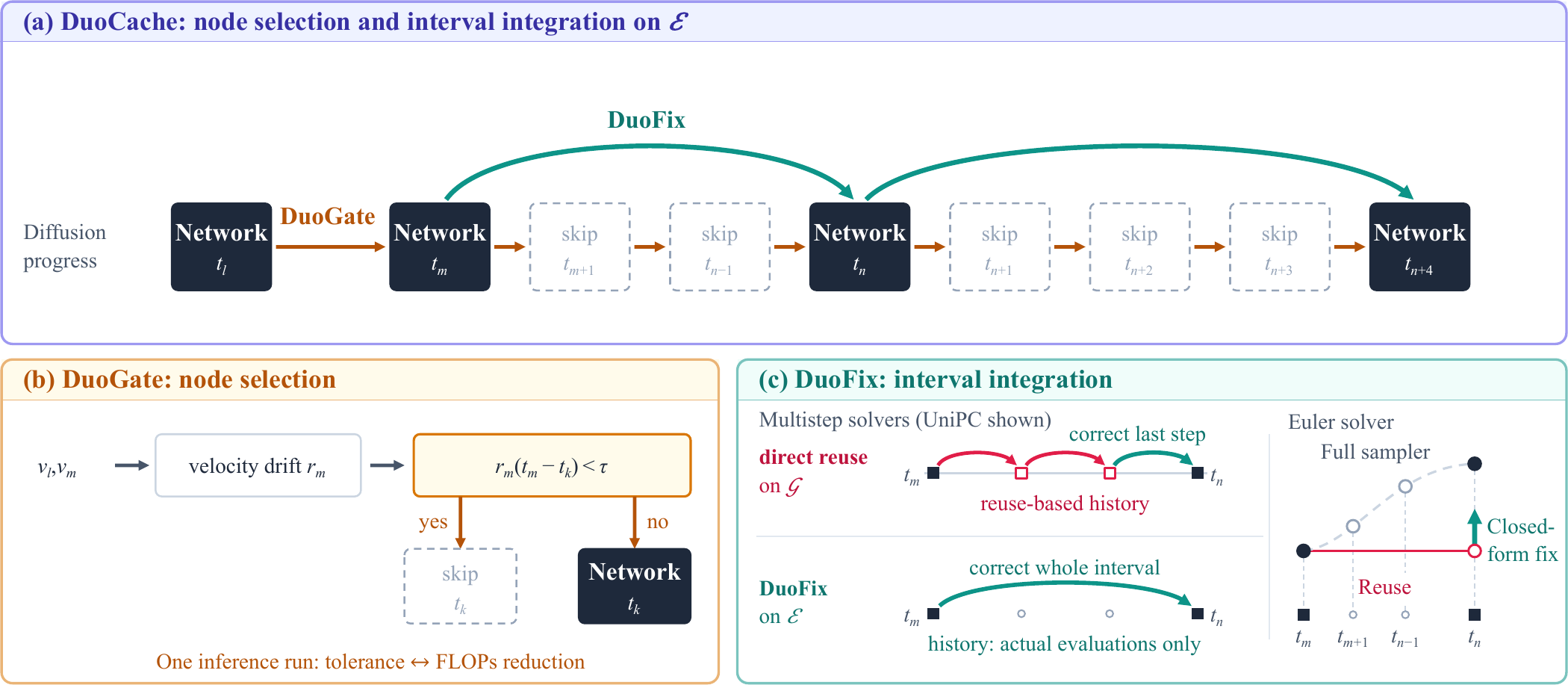}
    \caption{\textbf{Overview of \method.}
    (a) All time blocks belong to the full sampling grid $\igrid$; black Network blocks form the sparse evaluation grid $\egrid$. \duogate checks each candidate node on $\igrid$ to evaluate or skip (orange arrows), while \duofix advances and corrects the state between consecutive actual evaluations (green arrows).
    (b) \duogate compares predicted velocity change with a tolerance. One inference run relates tolerance to mean FLOPs, allowing budget-based tolerance selection.
    (c) For UniPC, \duofix replaces fine-grid reuse with actual-evaluation history and evaluation-grid integration. Euler uses a closed-form endpoint correction.}
    \label{fig:method}
\end{figure*}

\subsection{Generative Model Acceleration}
\label{sec:related-diffusion}
Diffusion models have demonstrated strong potential for high-quality image and video generation~\cite{ddpm,scoresde,qwenimage,wan}.
Flow Matching (FM) learns a velocity field and can use linear conditional paths between noise and data to simplify integration and improve sampling efficiency and generation quality~\cite{flowmatching}.
Consequently, it has become a mainstream paradigm in modern diffusion models~\cite{qwenimage,flux2,wan}.
Nevertheless, denoising relies on numerical solvers such as Euler and UniPC~\cite{unipc} to repeatedly evaluate neural networks such as Diffusion Transformers (DiTs)~\cite{dit}, resulting in substantial computational cost.

Existing acceleration methods reduce either the number or the cost of network evaluations.
Distillation methods such as DMD~\cite{dmd} train models for few-step sampling.
SVDQuant~\cite{svdquant} and SageAttention~\cite{sageattention} reduce per-step cost through low-bit quantization and efficient attention.

\subsection{Caching-based Acceleration}
\label{sec:related-caching}
Caching accelerates sampling without retraining by reusing features, modules, or tokens across timesteps~\cite{deepcache,fora,pab,deltadit,toca,adacache}.
Existing approaches include threshold-based online refresh policies~\cite{teacache,seacache,easycache,dicache}, offline evaluation-schedule optimization~\cite{lemica,tacache}, and prediction or compensation of reuse errors~\cite{taylorseer,abcache,foca,ertacache}.

TeaCache~\cite{teacache} accumulates rescaled input-feature changes and refreshes when their sum reaches a threshold.
LeMiCa~\cite{lemica} searches an error-weighted graph for an evaluation schedule under a compute budget.
ERTACache~\cite{ertacache} combines offline residual profiling, timestep adjustment, and explicit error correction to reduce error propagation.

From an ODE perspective, \method formulates caching acceleration as node selection and interval integration on a sparse evaluation grid.
Through \duogate, \method selects nodes from observed velocity drift and relates the tolerance to computational cost using one inference run.
Through \duofix, it aligns integration intervals and multistep history with actual evaluations and extends the design to the single-step Euler solver through a closed-form endpoint correction relative to the full sampler's discrete updates.
These integration updates use information available during sampling, without offline fitting of error-correction coefficients.

\section{Preliminaries}
\label{sec:prelim}

\subsection{Flow-Matching Sampling}
Flow Matching (FM)~\cite{flowmatching} has become a mainstream paradigm for modern diffusion models, learning a velocity field that generates samples through numerical integration.
Let $x_0$ denote the clean data representation of an image or video.
For images, $x_0\in\mathbb R^{H\times W\times C}$, and for videos, $x_0\in\mathbb R^{H\times W\times F\times C}$, where $H,W,F,C$ denote height, width, frame count, and channels.
Given condition $c$, draw independent noise $x_1\sim\mathcal N(0,I)$ and apply linear noising~\cite{flowmatching}:
\[
    x_t=(1-t)x_0+t x_1, \qquad t\in[0,1].
\]
For a given endpoint pair $(x_0,x_1)$, the target velocity is $x_1-x_0$.
Let $v_\theta(x,t,c)$ be the network-predicted velocity field.
The network is trained with
\[
    \mathcal L_{\mathrm{FM}}(\theta)
    =\mathbb E\!\left[\left\|v_\theta(x_t,t,c)-(x_1-x_0)\right\|_2^2\right].
\]
After training, the network predicts the velocity of the current sampling state.
For fixed $c$, the generated trajectory satisfies
\begin{equation}
    \frac{\mathrm d x(t)}{\mathrm d t}=v_\theta(x(t),t,c).
    \label{eq:ode}
\end{equation}
During denoising, the solver starts from $x(1)=x_1\sim\mathcal N(0,I)$ and integrates toward decreasing $t$ to obtain $x(0)$.

The full sampler uses the full sampling grid $\igrid=\{t_0,\ldots,t_N\}$, with $1=t_0>\cdots>t_N=0$.
The state at node $t_k$ is denoted by $x(t_k)$.
Each step $k=0,\ldots,N-1$ evaluates the network and advances to the next node.
Let $\vel_k=v_\theta(x(t_k),t_k,c)$. For the Euler solver, the update is
\[
    x(t_{k+1})=x(t_k)+(t_{k+1}-t_k)\vel_k.
\]
Neighboring sampling steps often produce redundant network outputs and intermediate features, which caching exploits by reusing computation~\cite{teacache,seacache}.
Multistep solvers such as UniPC~\cite{unipc} and DPM++~\cite{dpmsolverpp} also use previous predictions and their evaluation times, so the contents of their history affect later updates.

\subsection{Caching Across Sampling Steps}
A \emph{refresh} evaluates the network and updates the cached velocity; a \emph{cache hit} skips the network evaluation and reuses that velocity.
An adaptive cache uses an inexpensive proxy to decide when to refresh.
Let $\phi$ extract a feature from $x(t_k)$ and $t_k$.
A common proxy is the relative change between adjacent steps,
\[
    f_k=\phi(x(t_k),t_k), \qquad
    d_k=\frac{\|f_k-f_{k-1}\|}{\|f_{k-1}\|},
\]
where $\|\cdot\|$ denotes a norm.
TeaCache~\cite{teacache} uses timestep-modulated input features, rescales this change to estimate output change, and accumulates the scores.
It refreshes when the sum exceeds a threshold $\delta$, then resets the sum.
SeaCache~\cite{seacache} keeps this rule and measures distance after spectral filtering.

We call state updates using a cached velocity \emph{direct reuse}, and the span between consecutive actual evaluations a \emph{reuse interval}.

\section{Method}
\label{sec:method}

\subsection{Caching on the Sparse Evaluation Grid}
\label{sec:grids}
\Cref{fig:method}(a) illustrates node selection on the full sampling grid $\igrid$ defined in \cref{sec:prelim}.
Black Network blocks mark actual evaluations and form the sparse evaluation grid $\egrid\subseteq\igrid$; between consecutive evaluations $t_m>t_n$, nodes $t_{m+1},\ldots,t_{n-1}$ are skipped.
Its size determines network-evaluation cost, and node spacing determines how long an earlier prediction is reused.
However, selecting evaluation nodes alone does not fully specify the cached sampler: the same evaluation grid can produce different sampling results under different integration rules.

\method therefore addresses both evaluation-grid construction and integration on this grid.
\duogate uses available evaluations to select the next evaluation node online.
\duofix organizes interval updates and multistep history around actual evaluation nodes, allowing refreshed predictions to participate in integration across reuse intervals.

For notation, let $\hat x(t_k)$ be the predicted state, $x(t_k)$ the corrected state, and $\vel_k=v_\theta(\hat x(t_k),t_k,c)$.
Between consecutive evaluation nodes $t_m$ and $t_n$, the interval prediction is
\begin{equation}
    \hat x(t_n)=\Phi\bigl(x(t_m),\vel_m,\mathcal H_m;t_m\to t_n\bigr),
    \label{eq:big}
\end{equation}
where $\Phi$ is the prediction update and $\mathcal H_m$ is the history retained by the integration rule.
\Cref{sec:fix} specifies how to construct history and use refreshed predictions.
Our fidelity reference remains the original full sampler's discrete output.

\begin{table}[t]
\centering
\scriptsize
\setlength{\tabcolsep}{1.4pt}
\renewcommand{\arraystretch}{1.15}
\caption{\textbf{Quantitative comparison on Qwen-Image and FLUX.2.}}
\label{tab:image}
\begin{tabular*}{\linewidth}{@{\extracolsep{\fill}}lccccccc@{}}
\toprule
& \multicolumn{2}{c}{Efficiency} & \multicolumn{3}{c}{Fidelity to full sampler} & \multicolumn{2}{c}{No reference} \\
\cmidrule(lr){2-3}\cmidrule(lr){4-6}\cmidrule(l){7-8}
Method & FLOPs & Speed-up & LPIPS $\downarrow$ & SSIM $\uparrow$ & PSNR $\uparrow$ & VQA $\uparrow$ & HPSv2.1 $\uparrow$ \\
\midrule
\multicolumn{8}{@{}l}{\textbf{Qwen-Image}} \\
Vanilla (50 steps) & 1.00 & 1.00$\times$ & -- & -- & -- & 0.849 & 0.296 \\
Vanilla (25 steps) & 0.500 & 2.01$\times$ & 0.1828 & 0.8281 & 20.70 & \textbf{0.857} & 0.293 \\
LeMiCa~\cite{lemica} & 0.500 & 1.98$\times$ & 0.0533 & 0.9539 & 31.27 & 0.844 & 0.292 \\
SeaCache~\cite{seacache} & 0.479 & 2.04$\times$ & 0.0423 & 0.9557 & 30.64 & 0.842 & \textbf{0.295} \\
EasyCache~\cite{easycache} & 0.499 & 1.98$\times$ & 0.0368 & 0.9621 & 30.66 & 0.849 & 0.292 \\
\method & 0.478 & 2.07$\times$ & \textbf{0.0242} & \textbf{0.9762} & \textbf{33.85} & 0.848 & \textbf{0.295} \\
\midrule
TeaCache~\cite{teacache} & 0.320 & 3.04$\times$ & 0.1759 & 0.8324 & 20.75 & \textbf{0.856} & \textbf{0.293} \\
LeMiCa~\cite{lemica} & 0.340 & 2.89$\times$ & 0.0903 & 0.9195 & 27.13 & 0.849 & 0.291 \\
SeaCache~\cite{seacache} & 0.320 & 3.01$\times$ & 0.1102 & 0.8941 & 24.55 & 0.851 & \textbf{0.293} \\
EasyCache~\cite{easycache} & 0.325 & 3.02$\times$ & 0.1108 & 0.9087 & 25.78 & 0.846 & 0.289 \\
\method & 0.320 & 3.07$\times$ & \textbf{0.0792} & \textbf{0.9260} & \textbf{27.96} & 0.844 & 0.292 \\
\midrule
\multicolumn{8}{@{}l}{\textbf{FLUX.2 [klein] 9B}} \\
Vanilla (50 steps) & 1.00 & 1.00$\times$ & -- & -- & -- & 0.841 & 0.282 \\
Vanilla (25 steps) & 0.500 & 2.00$\times$ & 0.2323 & 0.7644 & 17.93 & \textbf{0.842} & 0.279 \\
LeMiCa~\cite{lemica} & 0.520 & 1.91$\times$ & 0.0748 & 0.9169 & 27.24 & 0.837 & 0.280 \\
SeaCache~\cite{seacache} & 0.486 & 2.02$\times$ & 0.1313 & 0.8569 & 22.46 & 0.841 & 0.280 \\
EasyCache~\cite{easycache} & 0.473 & 2.08$\times$ & 0.0879 & 0.9007 & 24.52 & 0.836 & 0.279 \\
\method & 0.477 & 2.07$\times$ & \textbf{0.0571} & \textbf{0.9332} & \textbf{27.55} & 0.835 & \textbf{0.281} \\
\midrule
LeMiCa~\cite{lemica} & 0.400 & 2.47$\times$ & 0.1277 & 0.8576 & 23.16 & 0.830 & 0.277 \\
SeaCache~\cite{seacache} & 0.400 & 2.47$\times$ & 0.1670 & 0.8204 & 20.44 & 0.839 & 0.279 \\
EasyCache~\cite{easycache} & 0.414 & 2.39$\times$ & 0.1074 & 0.8790 & 23.19 & 0.838 & 0.278 \\
\method & 0.402 & 2.46$\times$ & \textbf{0.0782} & \textbf{0.9104} & \textbf{25.32} & \textbf{0.841} & \textbf{0.280} \\
\bottomrule
\end{tabular*}
\end{table}
\begin{figure*}[t]
    \centering
    \includegraphics[width=\linewidth]{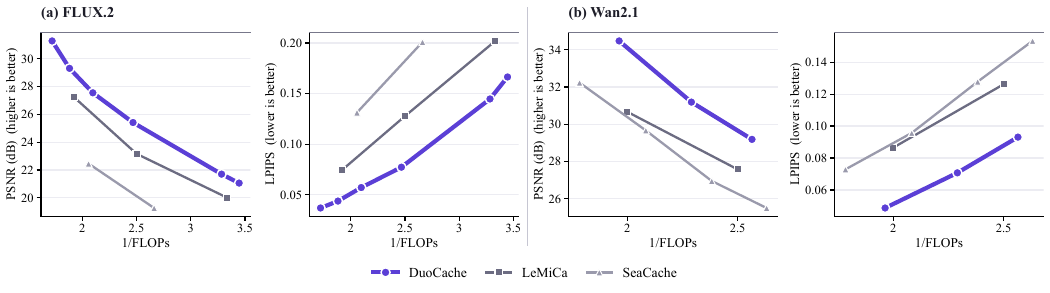}
    \caption{\textbf{The empirical fidelity--compute Pareto frontier.} PSNR and LPIPS to the full sampler against inverse normalized FLOPs for \method, LeMiCa~\cite{lemica}, and SeaCache~\cite{seacache}. Panels (a) and (b) show FLUX.2 with Euler and Wan2.1 with UniPC, respectively. Markers are measured runs connected by method. Measured speed-ups are reported in \cref{tab:image,tab:wan}.}
    \label{fig:pareto}
\end{figure*}

\begin{figure*}[t]
    \centering
    \includegraphics[width=\linewidth]{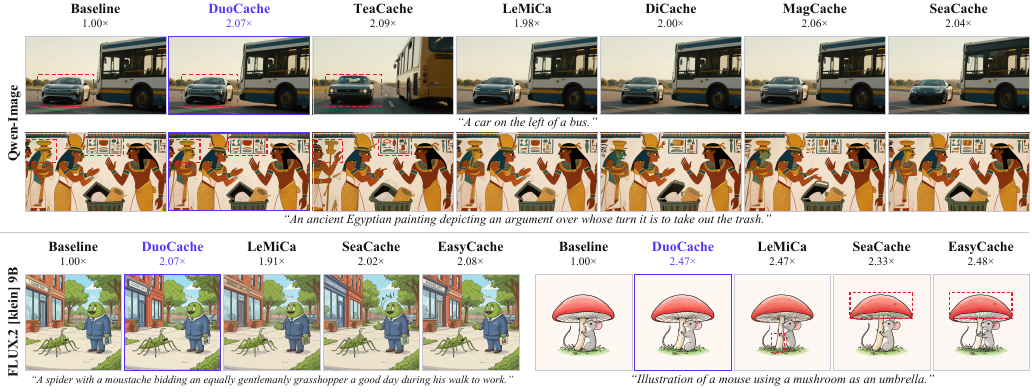}
    \caption{\textbf{Visual comparison on DrawBench.} The top two strips show Qwen-Image, and the bottom two show FLUX.2 [klein] 9B.}
    \label{fig:qualitative}
\end{figure*}

\subsection{\duogate: Evaluation Grid Construction}
\label{sec:where}
As illustrated in \cref{fig:method}(b), \duogate estimates velocity drift from actual evaluation history and decides whether to skip or evaluate the network at each candidate $t_k$, constructing the evaluation grid online.

\paragraph{Predicting velocity change.}
At the latest evaluation $t_m$, we use the preceding evaluation $t_l>t_m$ to estimate relative velocity drift per unit time,
\begin{equation}
    \rate_m=
    \frac{1}{t_l-t_m}\,
    \frac{\|\vel_l-\vel_m\|_2}{\|\vel_m\|_2}.
    \label{eq:rate}
\end{equation}
This estimate uses only the two available network outputs.
Under the locally linear velocity model, $\rate_m(t_m-t_k)$ predicts relative velocity change from the last evaluation to candidate node $t_k$.
After the fully evaluated prefix and before the final endpoint, the gate skips the full network while
\begin{equation}
    \rate_m(t_m-t_k)<\tol.
    \label{eq:gate}
\end{equation}
When the predicted change reaches $\tol$, the candidate becomes the next evaluation node $t_n=t_k$, where the network is evaluated and the drift is updated.
The distance term lets the score change as candidate nodes advance even without a new evaluation, allowing refreshes to resume after reuse.

\paragraph{Budget calibration enabled by \duogate.}
The form of \duogate also enables budget calibration.
For a fixed model and sampling configuration, the mean evaluation count $\bar n$ and tolerance $\tol$ approximately satisfy
\begin{equation}
    \bar n\approx g+\frac{A}{\tol}.
    \label{eq:budget-law}
\end{equation}
Here $g$ is the fully evaluated prefix length and $A$ is a calibration constant.
We run calibration prompts at one tolerance $\tol_{\mathrm{cal}}$ and record their mean evaluation count $\bar n_{\mathrm{cal}}$.
This estimates $A$ and the tolerance for a target mean count,
\begin{equation}
\begin{aligned}
    A&\approx(\bar n_{\mathrm{cal}}-g)\tol_{\mathrm{cal}},\\
    \tol_{\mathrm{target}}&\approx
      \frac{A}{\bar n_{\mathrm{target}}-g}.
\end{aligned}
\label{eq:budget-inverse}
\end{equation}
For the same model and sampling configuration, the calibrated relation predicts mean FLOPs from a tolerance and can be inverted to obtain tolerances for target mean budgets without an additional threshold sweep.

\subsection{\duofix: Integration on the Evaluation Grid}
\label{sec:fix}
\paragraph{Interval integration with multistep solvers.}
\label{sec:how}
Taking UniPC~\cite{unipc} as an example, caching methods such as TeaCache~\cite{teacache} retain step-by-step solver updates on the full sampling grid even when network computations are reused, as illustrated in \cref{fig:method}(c).
Starting from $t_m$, the solver advances along the full sampling grid and stores each node's data prediction in history; these historical predictions and the current prediction jointly determine subsequent updates.
With full sampling, each stored prediction comes from a network evaluation at its corresponding node.
With caching, however, skipped nodes supply reused predictions in place of fresh network evaluations.
When the velocity $\vel_m$ is reused at $t_j$, the solver constructs $D_j=x(t_j)-t_j\vel_m$ and stores it as the data prediction for that node.
The reuse error thus enters both the state update and multistep history, influencing subsequent integration.
At the next actual evaluation $t_n$, the native corrector starts from $x(t_{n-1})$ and corrects only the last sampling step; the new prediction does not recompute the preceding reuse interval.

To address this issue, we introduce \duofix as a simple modification: replace step-by-step updates with interval integration of the form in \cref{eq:big}.
The solver retains its native prediction and correction formulas, using only actual evaluations to construct history.

The ablations in \cref{sec:ablations} further show that interval integration reduces the output error caused by reuse compared with step-by-step integration.

\paragraph{Extension to Euler.}
Euler uses only the current velocity, with neither history nor a corrector.
Crossing the entire interval with $\vel_m$ is equivalent to direct reuse, so simply applying Euler integration on the evaluation grid does not change the result.
We therefore derive a closed-form endpoint correction from the evaluated endpoint velocities, extending \duofix's interval-integration approach to Euler, a solver without history.

For Flow Matching (FM) models~\cite{flowmatching}, we use the evaluated endpoint velocities to correct the displacement error caused by direct reuse:
\[
    \widetilde v_k=\vel_m+a(t_k-t_m),
    \qquad a=\frac{\vel_n-\vel_m}{t_n-t_m}.
\]
Substitute this line into the Euler updates and let $h=t_n-t_m$ and $\Delta_k=t_{k+1}-t_k$.
Relative to holding $\vel_m$, the modeled additional displacement is $a\sum_{k=m}^{n-1}\Delta_k(t_k-t_m)$.
Summing the sampling-step contributions gives the closed-form endpoint correction
\begin{equation}
\begin{aligned}
    x(t_n)&=\hat x(t_n)+c_{mn}(\vel_n-\vel_m),\\
    c_{mn}&=\frac{h^2-\sum_{k=m}^{n-1}\Delta_k^2}{2h}.
\end{aligned}
\label{eq:fix}
\end{equation}
\duofix uses the refreshed velocity to correct state error accumulated during the preceding reuse interval.

\begin{figure}[t]
    \centering
    \includegraphics[width=\linewidth]{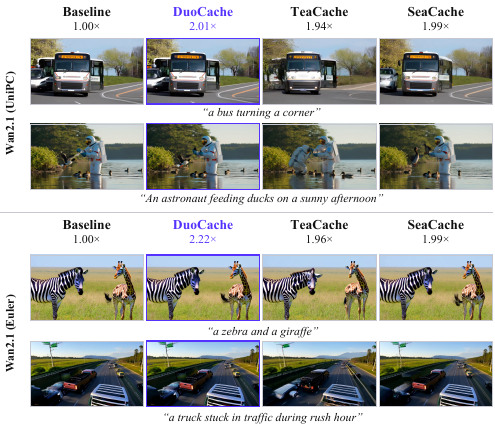}
    \caption{\textbf{Video generation on Wan2.1.} UniPC (top) and Euler (bottom).}
    \label{fig:qualitative-video}
\end{figure}

\section{Experiments}
\label{sec:experiments}

\subsection{Experimental Setup}
\label{sec:setup}
\paragraph{Model configurations.}
We evaluate Qwen-Image~\cite{qwenimage} and FLUX.2 [klein] base 9B~\cite{flux2} for image generation and Wan2.1 1.3B~\cite{wan} for video generation.
All models are sampled for 50 steps using their default configurations. We time these models on NVIDIA A800 GPUs.

\paragraph{Baseline configurations.}
All caching baselines follow their official reference implementations~\cite{lemica,seacache,easycache,magcache,teacache,dicache,ertacache}. Vanilla denotes native sampling without caching, with 50 or 25 steps indicated in parentheses.
Following MagCache~\cite{magcache}, we fully evaluate the first 20\% of steps for all caches except LeMiCa and ERTACache, which retain their fixed evaluation schedules.

\paragraph{Evaluation protocol.}
Image experiments use the full DrawBench~\cite{imagen}, and Wan2.1 uses 300 prompts sampled evenly across the 16 VBench dimensions~\cite{vbench}, following MagCache's use of a subset~\cite{magcache}.
Methods share prompts, seeds, and sampling settings within each model, solver, and step count.
All fidelity and quality metrics are computed from saved outputs: PNG files for images and MP4 files for videos, for both the full sampler and caching methods.
We measure fidelity to paired Vanilla (50 steps) outputs with LPIPS, SSIM, and PSNR~\cite{lpips,ssim,wang2009mse}, and report VQAScore (VQA), HPSv2.1, and VBench~\cite{vqascore,hpsv2,hpsv21,vbench}.
We estimate normalized FLOPs from the Transformer-block computation actually executed, including partially executed blocks, relative to Vanilla (50 steps).
Speed-up is the mean measured runtime of Vanilla (50 steps) divided by that of the evaluated method on the same prompts.

\begin{table}[tb]
    \centering
    \scriptsize
    \setlength{\tabcolsep}{1.5pt}
    \renewcommand{\arraystretch}{1.15}
    \caption{\textbf{Quantitative comparison on Wan2.1.}}
    \label{tab:wan}
    \begin{tabular*}{\linewidth}{@{\extracolsep{\fill}}lcccccc@{}}
        \toprule
        & \multicolumn{2}{c}{Efficiency} & \multicolumn{3}{c}{Fidelity to full sampler} & No ref. \\
        \cmidrule(lr){2-3}\cmidrule(lr){4-6}\cmidrule(l){7-7}
        Method & FLOPs & Speed-up & LPIPS $\downarrow$ & SSIM $\uparrow$ & PSNR $\uparrow$ & VBench $\uparrow$ \\
        \midrule
        \multicolumn{7}{@{}l}{\textbf{Wan2.1, UniPC}~\cite{unipc}} \\
        Vanilla (50 steps) & 1.00 & 1.00$\times$ & -- & -- & -- & 82.21 \\
        Vanilla (25 steps) & 0.500 & 1.95$\times$ & 0.4374 & 0.5634 & 14.95 & 81.89 \\
        LeMiCa~\cite{lemica} (25) & 0.500 & 1.93$\times$ & 0.0865 & 0.9350 & 30.67 & 82.14 \\
        SeaCache~\cite{seacache} (0.2) & 0.480 & 1.99$\times$ & 0.0957 & 0.9258 & 29.67 & \textbf{82.22} \\
        EasyCache~\cite{easycache} (0.03) & 0.469 & 2.06$\times$ & 0.1120 & 0.9056 & 28.28 & 81.44 \\
        ERTACache~\cite{ertacache} & 0.740 & 2.01$\times$ & 0.1297 & 0.8703 & 25.57 & 82.19 \\
        \method ($\tol{=}0.08$) & 0.437 & 2.21$\times$ & \textbf{0.0707} & \textbf{0.9427} & \textbf{31.19} & 82.09 \\
        \midrule
        LeMiCa~\cite{lemica} (20) & 0.400 & 2.38$\times$ & 0.1262 & 0.8935 & 27.58 & 82.14 \\
        SeaCache~\cite{seacache} (0.3) & 0.380 & 2.47$\times$ & 0.1533 & 0.8587 & 25.50 & \textbf{82.56} \\
        EasyCache~\cite{easycache} (0.05) & 0.381 & 2.50$\times$ & 0.1684 & 0.8427 & 25.61 & 81.47 \\
        \method ($\tol{=}0.1$) & 0.390 & 2.46$\times$ & \textbf{0.0931} & \textbf{0.9213} & \textbf{29.19} & 82.06 \\
        \midrule
        \multicolumn{7}{@{}l}{\textbf{Wan2.1, Euler}} \\
        Vanilla (50 steps) & 1.00 & 1.00$\times$ & -- & -- & -- & 82.53 \\
        Vanilla (25 steps) & 0.500 & 1.95$\times$ & 0.4004 & 0.6007 & 16.51 & 82.17 \\
        LeMiCa~\cite{lemica} (25) & 0.500 & 1.95$\times$ & 0.0828 & 0.9370 & 31.45 & 82.36 \\
        SeaCache~\cite{seacache} (0.2) & 0.480 & 1.99$\times$ & 0.0867 & 0.9312 & 30.72 & 82.41 \\
        EasyCache~\cite{easycache} (0.03) & 0.467 & 2.06$\times$ & 0.1047 & 0.9102 & 29.12 & 81.20 \\
        \method ($\tol{=}0.075$) & 0.437 & 2.22$\times$ & \textbf{0.0698} & \textbf{0.9406} & \textbf{32.26} & \textbf{82.48} \\
        \midrule
        LeMiCa~\cite{lemica} (20) & 0.400 & 2.40$\times$ & 0.1211 & 0.8965 & 28.37 & 82.33 \\
        SeaCache~\cite{seacache} (0.25) & 0.419 & 2.27$\times$ & 0.1162 & 0.8982 & 28.11 & \textbf{82.43} \\
        EasyCache~\cite{easycache} (0.05) & 0.380 & 2.52$\times$ & 0.1611 & 0.8478 & 26.24 & 80.94 \\
        \method ($\tol{=}0.086$) & 0.407 & 2.36$\times$ & \textbf{0.0815} & \textbf{0.9287} & \textbf{31.00} & 82.22 \\
        \bottomrule
    \end{tabular*}
\end{table}

\subsection{Quantitative Comparison}

\paragraph{Text-to-image generation.}
\Cref{tab:image} shows that \method achieves the best LPIPS, SSIM, and PSNR on both Qwen-Image and FLUX.2 at comparable FLOPs across the tested budget groups.
At approximately $2\times$ speed-up on Qwen-Image, it reduces LPIPS by 34\% relative to EasyCache; at approximately $2.5\times$ speed-up on FLUX.2, the reduction is 39\% relative to LeMiCa.

\Cref{tab:image} also shows that \method's VQAScore and HPSv2.1 remain close to the full sampler.
Its HPSv2.1 exceeds the compared caches at both FLUX.2 budgets and is slightly below TeaCache and SeaCache at the lower Qwen-Image budget.
VQAScore measures prompt alignment and HPSv2.1 predicts human preference~\cite{vqascore,hpsv21}.
These scores need not increase with fidelity to the full sampler's output, but their proximity to the full-sampler scores suggests that prompt alignment and predicted human preference are largely preserved after caching.
The Pareto curves in \cref{fig:pareto}(a) further show a better fidelity--compute trade-off across the tested FLOPs budgets.

\paragraph{Text-to-video generation.}
\Cref{tab:wan} shows that \method achieves the best LPIPS, SSIM, and PSNR on Wan2.1 with both UniPC and Euler at comparable FLOPs across the tested budget groups.
With UniPC at approximately $2.5\times$ speed-up, it reduces LPIPS by 26\% relative to LeMiCa; with Euler at approximately $2.4\times$ speed-up, the reduction is 33\%.

\method's VBench scores remain close to those of the corresponding full samplers (\cref{tab:wan}).
VBench assesses video quality and semantic consistency.
Its scores need not increase with reference fidelity, but their proximity to the full-sampler scores suggests that video quality and semantic consistency are largely preserved after caching.
The Pareto curves in \cref{fig:pareto}(b) further show a better fidelity--compute trade-off across the tested FLOPs budgets.

\begin{figure}[!t]
\centering
\includegraphics[width=\linewidth]{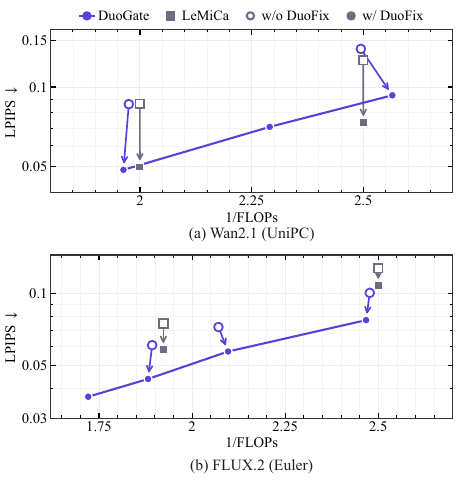}
\caption{\textbf{Effect of DuoFix.} LPIPS--compute trade-offs on (a) Wan2.1 with UniPC and (b) FLUX.2 with Euler. Hollow and filled markers denote w/o and w/ DuoFix. LeMiCa pairs use the same evaluation nodes; DuoGate variants are compared at nearby compute. Both node-selection strategies benefit from DuoFix, while their relative fidelity depends on the model and budget.}
\label{fig:fix-comparison}
\end{figure}

\begin{table}[!htb]
    \centering
    \scriptsize
    \setlength{\tabcolsep}{2pt}
    \renewcommand{\arraystretch}{1.15}
    \caption{\textbf{Ablating the gate score.} All variants use the Euler solver and apply \duofix.}
    \label{tab:gate}
    \begin{tabular*}{\linewidth}{@{\extracolsep{\fill}}lcccccc@{}}
        \toprule
        \textbf{Wan2.1} & \multicolumn{3}{c}{0.5 FLOPs} & \multicolumn{3}{c}{0.4 FLOPs} \\
        \cmidrule(lr){2-4}\cmidrule(lr){5-7}
        Gate & FLOPs & LPIPS $\downarrow$ & VBench $\uparrow$ & FLOPs & LPIPS $\downarrow$ & VBench $\uparrow$ \\
        \midrule
        \method & 0.517 & \textbf{0.0484} & \textbf{82.47} & 0.407 & \textbf{0.0815} & \textbf{82.22} \\
        Error only & 0.498 & 0.2611 & 79.01 & 0.432 & 0.2948 & 78.90 \\
        Rate only & 0.511 & 0.2790 & 80.62 & 0.406 & 0.3190 & 79.92 \\
        \midrule
        \textbf{FLUX.2 9B} & \multicolumn{3}{c}{0.5 FLOPs} & \multicolumn{3}{c}{0.4 FLOPs} \\
        \cmidrule(lr){2-4}\cmidrule(lr){5-7}
        Gate & FLOPs & LPIPS $\downarrow$ & VQA $\uparrow$ & FLOPs & LPIPS $\downarrow$ & VQA $\uparrow$ \\
        \midrule
        \method & 0.531 & \textbf{0.0438} & \textbf{0.838} & 0.405 & \textbf{0.0773} & \textbf{0.841} \\
        Error only & 0.520 & 0.2619 & 0.797 & 0.400 & 0.3327 & 0.768 \\
        Rate only & 0.520 & 0.2842 & 0.819 & 0.400 & 0.3416 & 0.789 \\
        \bottomrule
    \end{tabular*}
\end{table}

\begin{table}[t]
    \centering
    \scriptsize
    \setlength{\tabcolsep}{1.5pt}
    \renewcommand{\arraystretch}{1.15}
    \caption{\textbf{\duofix ablation at 0.50 FLOPs.}}
    \label{tab:fixours}
    \begin{tabular*}{\linewidth}{@{\extracolsep{\fill}}llcccccc@{}}
        \toprule
        & & \multicolumn{2}{c}{LPIPS $\downarrow$} & \multicolumn{2}{c}{PSNR $\uparrow$} & \multicolumn{2}{c}{VBench / VQA $\uparrow$} \\
        \cmidrule(lr){3-4}\cmidrule(lr){5-6}\cmidrule(l){7-8}
        Model & Solver & w/o & w/ & w/o & w/ & w/o & w/ \\
        \midrule
        Wan2.1 & UniPC & 0.0862 & \textbf{0.0487} & 31.77 & \textbf{34.48} & 82.28 & \textbf{82.36} \\
        Wan2.1 & Euler & 0.0791 & \textbf{0.0484} & 33.01 & \textbf{35.49} & \textbf{82.51} & 82.47 \\
        \midrule
        FLUX.2 9B & Euler & 0.0723 & \textbf{0.0571} & 26.00 & \textbf{27.55} & \textbf{0.838} & 0.835 \\
        \bottomrule
    \end{tabular*}
\end{table}

\subsection{Qualitative Comparison}
At comparable acceleration settings, \method better preserves the full sampler's subject counts, appearance, and spatial layouts.
The compared caches introduce additional subjects or change layouts in some examples (\cref{fig:qualitative,fig:qualitative-video}).
On Qwen-Image, \method better preserves the appearance of the car and bus in the reference.
On FLUX.2, \method preserves the reference mushroom's curved stem and plain red cap. LeMiCa produces a straighter stem, while SeaCache and EasyCache add distinct spots to the cap.
In the Wan2.1 astronaut example, it retains the single astronaut, while TeaCache introduces a second.

\subsection{Ablation Studies}
\label{sec:ablations}

\paragraph{Ablating the gate criterion.}
We isolate the gate score by fixing the fully evaluated prefix and \duofix.
Using the notation of \cref{eq:rate}, we write the full score at candidate node $t_k$ and mark the terms used by each variant.
\[
s_k =
\underbrace{
    \underbrace{\frac{\|\vel_l-\vel_m\|_2}{\|\vel_m\|_2}}_{\text{Error only}}
    \cdot \frac{1}{t_l-t_m}
}_{\text{Rate only}}
\cdot (t_m-t_k).
\]
Each variant skips evaluation when its score is below its own tolerance and refreshes otherwise.
\Cref{tab:gate} shows that full \duogate substantially reduces LPIPS relative to both ablations across the tested models and compute budgets.

Beyond degraded fidelity, both ablations can cause the adaptive refresh behavior to collapse.
After the first skip, the score remains fixed, so the gate cannot trigger a new evaluation as the reuse interval grows; other samples may keep triggering evaluations at every step, degenerating into full-step sampling without caching.
These failures show that the interval-length term is essential for maintaining adaptive transitions between reuse and refresh.

\paragraph{Effectiveness of \duofix.}
We compare sampling with and without \duofix under the same online gate rule and fully evaluated prefix. Each run selects its own evaluation nodes.
\Cref{tab:fixours} shows substantial fidelity gains across models and solvers at about 0.5 FLOPs.
For example, \duofix reduces LPIPS by 43\% and raises PSNR by 2.70~dB on Wan2.1 with UniPC; with Euler, it reduces LPIPS by 39\% on Wan2.1 and 21\% on FLUX.2.
These findings demonstrate the effectiveness of \duofix with UniPC on Wan2.1 and with Euler on Wan2.1 and FLUX.2.

\paragraph{\duofix with existing caching methods.}
We keep the evaluation nodes of LeMiCa, SeaCache, and EasyCache fixed and apply \duofix to their integration intervals.
\Cref{tab:wherehow} compares each cache with its +DuoFix variant.
With UniPC on Wan2.1, +DuoFix reduces LPIPS by up to 49\%; with Euler on FLUX.2, the reduction reaches 30\% (\cref{tab:wherehow}).
These improvements show that \duofix can improve fidelity with schedules selected by other caches.

\Cref{fig:fix-comparison} shows that \duofix lowers LPIPS for both DuoGate and LeMiCa on Wan2.1 and FLUX.2, confirming that the integration gains extend across different node-selection strategies.
On Wan2.1 with UniPC, LeMiCa+\duofix is close to full \method near 0.5 FLOPs and achieves lower LPIPS near 0.4 FLOPs; on FLUX.2, \method retains lower LPIPS at the shown comparable budgets.
This difference may reflect their selection objectives: DuoGate responds to local velocity drift, whereas LeMiCa jointly optimizes the schedule using offline estimates of final-output error.

\begin{table}[tb]
    \centering
    \footnotesize
    \setlength{\tabcolsep}{3pt}
    \renewcommand{\arraystretch}{1.15}
    \caption{\textbf{\duofix with existing caching methods (LPIPS $\downarrow$).}}
    \label{tab:wherehow}
    \begin{tabular*}{\linewidth}{@{\extracolsep{\fill}}lccccc@{}}
        \toprule
        \textbf{Wan2.1}, 50 steps & & \multicolumn{2}{c}{UniPC} & \multicolumn{2}{c}{Euler} \\
        \cmidrule(lr){3-4}\cmidrule(l){5-6}
        Cache & FLOPs & Original & +DuoFix & Original & +DuoFix \\
        \midrule
        LeMiCa~\cite{lemica} $B{=}25$ & 0.50 & 0.0865 & \textbf{0.0500} & 0.0828 & \textbf{0.0504} \\
        LeMiCa~\cite{lemica} $B{=}20$ & 0.40 & 0.1262 & \textbf{0.0735} & 0.1211 & \textbf{0.0756} \\
        SeaCache~\cite{seacache} $\delta{=}0.2$ & 0.48 & 0.0957 & \textbf{0.0570} & 0.0867 & \textbf{0.0540} \\
        SeaCache~\cite{seacache} $\delta{=}0.25$ & 0.42 & 0.1278 & \textbf{0.0840} & 0.1162 & \textbf{0.0763} \\
        EasyCache~\cite{easycache} $0.03$ & 0.47 & 0.1120 & \textbf{0.0587} & 0.1047 & \textbf{0.0595} \\
        EasyCache~\cite{easycache} $0.05$ & 0.38 & 0.1684 & \textbf{0.0858} & 0.1611 & \textbf{0.0869} \\
        \midrule
        \textbf{FLUX.2 [klein] 9B} & & \multicolumn{4}{c}{Euler} \\
        \cmidrule(l){3-6}
        Cache & FLOPs & \multicolumn{2}{c}{Original} & \multicolumn{2}{c}{+DuoFix} \\
        \midrule
        LeMiCa~\cite{lemica} slow & 0.52 & \multicolumn{2}{c}{0.0748} & \multicolumn{2}{c}{\textbf{0.0581}} \\
        LeMiCa~\cite{lemica} medium & 0.40 & \multicolumn{2}{c}{0.1277} & \multicolumn{2}{c}{\textbf{0.1081}} \\
        SeaCache~\cite{seacache} $\delta{=}0.3$ & 0.49 & \multicolumn{2}{c}{0.1313} & \multicolumn{2}{c}{\textbf{0.1035}} \\
        SeaCache~\cite{seacache} $\delta{=}0.4$ & 0.38 & \multicolumn{2}{c}{0.2010} & \multicolumn{2}{c}{\textbf{0.1547}} \\
        EasyCache~\cite{easycache} $0.05$ & 0.58 & \multicolumn{2}{c}{0.0589} & \multicolumn{2}{c}{\textbf{0.0414}} \\
        EasyCache~\cite{easycache} $0.1$ & 0.43 & \multicolumn{2}{c}{0.1014} & \multicolumn{2}{c}{\textbf{0.0817}} \\
        \bottomrule
    \end{tabular*}
\end{table}

\subsection{\duogate: Tolerance and Compute}
\label{sec:budget-analysis}
For \emph{forward compute prediction}, we run inference once at the smallest tested tolerance and use \cref{eq:budget-law} to predict mean FLOPs at other tolerances on the same prompts.
For \emph{inverse budget selection}, we use \cref{eq:budget-inverse} to compute tolerances for target FLOPs and evaluate them on held-out prompts without further tuning.
\Cref{fig:budget-calibration} shows that mean absolute relative errors stay below 3\% in both directions on both FLUX.2 and Wan2.1.
These results demonstrate that \duogate enables accurate compute prediction and tolerance selection for target FLOPs, without treating the tolerance as a hyperparameter to retune for each budget.

\begingroup
\setlength{\intextsep}{6pt}
\begin{figure}[H]
\centering
\includegraphics[width=\linewidth]{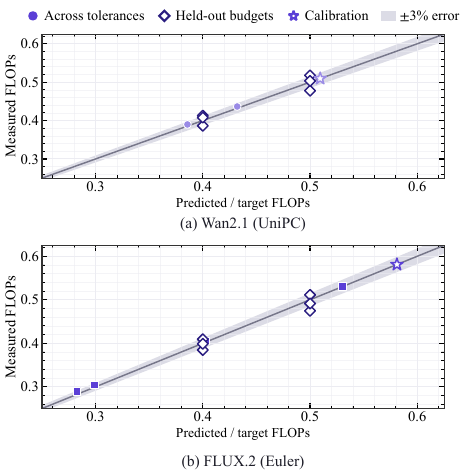}
\caption{\textbf{\duogate: tolerance--compute relationship.} Predicted or target versus measured normalized FLOPs on (a) Wan2.1 and (b) FLUX.2. Stars mark one-point calibration; filled markers test forward predictions at other tolerances on the same prompts. Diamonds test inversely selected tolerances on held-out prompts at the 0.4 and 0.5 FLOPs budgets. Shading marks a $\pm3\%$ relative-error reference band.}
\label{fig:budget-calibration}
\end{figure}

\endgroup

\section{Conclusion}
\label{sec:conclusion}

We presented \method, a training-free framework that formulates caching as node selection and interval integration on a sparse evaluation grid.
\duogate combines velocity-guided online selection with a tolerance--compute relation estimated from one inference run.
\duofix aligns solver updates and history with actual evaluations, using refreshed predictions to improve integration without additional network evaluations.
Experiments across image and video models demonstrate improved speed--output-fidelity trade-offs.

\paragraph{Limitations.}
On Wan2.1 with UniPC, LeMiCa's offline schedule with \duofix achieves lower LPIPS than \method at a nearby compute budget around 0.4 normalized FLOPs (\cref{fig:fix-comparison}).
This may be because local velocity drift does not fully capture the downstream effects of reuse, making online selection less effective in some settings than offline optimization of the full schedule.

\section*{LLM Usage Statement}
We used LLM-based coding assistants (Claude Code by Anthropic and Codex by OpenAI) throughout this work, under the authors' direction.
We used these tools to write and test experiment, evaluation, and plotting code and to draft, edit, and format the manuscript in \LaTeX.
We also used OpenAI and Anthropic models to obtain reviewer-style feedback on the manuscript.
The authors reviewed the outputs, verified the reported numbers against the experiment results, and take full responsibility for the paper.

{
    \small
    \bibliographystyle{ieeenat_fullname}
    \bibliography{main}
}

\end{document}